\documentclass[11pt]{article}

\usepackage[preprint]{acl}
\usepackage{times}
\usepackage{latexsym}
\usepackage[T1]{fontenc}
\usepackage[utf8]{inputenc}
\usepackage{microtype}
\usepackage{inconsolata}
\usepackage{graphicx}
\usepackage{amsmath}
\usepackage{amssymb}
\usepackage{booktabs}
\usepackage{algorithm}
\usepackage[noend]{algpseudocode}
\usepackage{xspace}
\usepackage{multirow}
\usepackage{url}
\usepackage{xcolor}
\usepackage{tikz}
\usetikzlibrary{arrows.meta,calc,positioning}

\newcommand{\method}{\textsc{NoGo}\xspace}
\newcommand{\ledger}{\mathcal{L}}
\newcommand{\clausedb}{\mathcal{C}}
\newcommand{\branchset}{\mathcal{B}}
\newcommand{\open}{\textsc{Open}}
\newcommand{\supported}{\textsc{Supported}}
\newcommand{\refuted}{\textsc{Refuted}}

\title{Learning from Failed Branches for Conflict-Driven Test-Time Reasoning}

\author{
Xin Zhang$^{1}$,
Haoran Chen$^{1}$,
Yuxuan Zhang$^{2}$,
Zeyu Liu$^{3}$,\\
\textbf{Yifan Zhao}$^{3}$,
\textbf{Minghao Xu}$^{2}$,
\textbf{Jiawei Sun}$^{1}$\\
$^{1}$School of Information Science and Engineering, Chongqing Jiaotong University\\
$^{2}$School of Computer Science, Beijing University of Posts and Telecommunications\\
$^{3}$College of Computer Science and Communication, Hunan University
}

\begin{document}
\maketitle

\begin{abstract}
Test-time search can improve language-model reasoning, but most methods discard a failed trajectory after scoring or rejecting it.
Consequently, semantically equivalent mistakes are rediscovered across samples.
We introduce \method, a training-free reasoning algorithm that turns failures into reusable search constraints.
\method represents each candidate solution as an obligation graph whose nodes are decision-critical claims.
When a verifier finds a contradiction, the algorithm minimizes its supporting assumptions into a semantic \emph{no-good}, stores this learned constraint in a global clause database, prunes every branch that entails it, and backjumps to the most recent implicated decision.
An activity-based scheduler prioritizes obligations that participate in recent conflicts.
This design adapts conflict-driven clause learning from discrete solvers to open-ended language reasoning while retaining natural-language generation.
We prove conditional pruning soundness, finite-universe termination, and characterize when conflict reuse amortizes its extraction cost.
A controlled simulation confirms the predicted savings as conflicts become more shared.
On four reasoning benchmarks, \method reaches 76.7\% average accuracy, 1.1 points above an obligation-only ablation that discards learned constraints, while using 4.8\% fewer tokens.
Its advantage grows with the token budget, and learned constraints prune branches with over 94\% precision.
\end{abstract}

\section{Introduction}

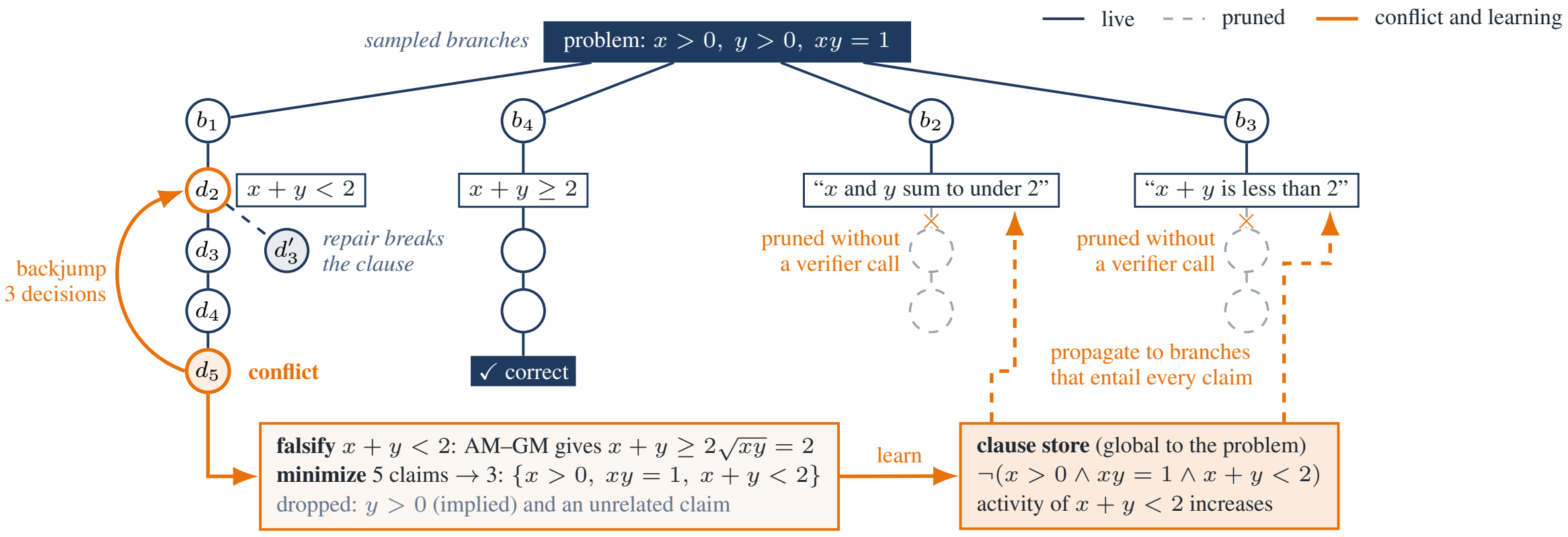
\begin{figure*}[t]
\centering
\resizebox{\textwidth}{!}{
\definecolor{cNavy}{HTML}{1E3A5F}
\definecolor{cAccent}{HTML}{E8710A}
\definecolor{cGrey}{HTML}{9AA5B1}
\definecolor{cInk}{HTML}{1F2933}
\begin{tikzpicture}[
  font=\footnotesize,
  >=Latex,
  dec/.style={circle, draw=cNavy, fill=white, line width=0.8pt,
    minimum size=4.6mm, inner sep=0pt, font=\scriptsize},
  dead/.style={circle, draw=cGrey, dashed, fill=white, line width=0.7pt,
    minimum size=4.6mm, inner sep=0pt},
  tag/.style={draw=cNavy, fill=white, line width=0.6pt, inner xsep=3pt,
    inner ysep=2pt, font=\scriptsize, text=cInk},
  edge/.style={draw=cNavy, line width=0.8pt},
  deadedge/.style={draw=cGrey, dashed, line width=0.7pt},
  hot/.style={draw=cAccent, line width=1.1pt},
  lab/.style={font=\scriptsize\itshape, text=cNavy!80},
  box/.style={draw=cAccent, line width=0.8pt, fill=cAccent!6,
    inner xsep=5pt, inner ysep=4pt, align=left, text=cInk, font=\scriptsize},
]

\node[draw=cNavy, fill=cNavy, text=white, inner xsep=6pt, inner ysep=3pt,
  font=\scriptsize] (root) at (7.6,-0.45)
  {problem: $x>0,\ y>0,\ xy=1$};

\foreach \n/\x in {1/2.0, 4/5.4, 2/9.8, 3/13.2}
  \node[dec] (h\n) at (\x,-1.3) {$b_\n$};
\foreach \n in {1,4,2,3}
  \draw[edge] (root) -- (h\n);
\node[lab, anchor=east] at (5.6,-0.45) {sampled branches};

\node[dec, draw=cAccent, line width=1.1pt] (d2) at (2.0,-2.05) {$d_2$};
\node[tag, anchor=west] at (2.3,-2.05) {$x+y<2$};
\node[dec] (d3) at (2.0,-2.7) {$d_3$};
\node[dec] (d4) at (2.0,-3.35) {$d_4$};
\node[dec, draw=cAccent, fill=cAccent!12, line width=1.1pt] (d5) at (2.0,-4.0)
  {$d_5$};
\draw[edge] (h1) -- (d2) -- (d3) -- (d4) -- (d5);
\node[text=cAccent, font=\scriptsize\bfseries, anchor=west] at (2.3,-4.0)
  {conflict};
\draw[->, hot] (d5.west) to[out=160, in=200, looseness=1.3]
  node[midway, left, font=\scriptsize, text=cAccent, align=right]
  {backjump\\3 decisions} (d2.west);
\node[dec, fill=cNavy!10] (rep) at (2.85,-2.7) {$d_3'$};
\draw[edge, dashed] (d2) -- (rep);
\node[lab, anchor=west, align=left] at (3.1,-2.7) {repair breaks\\the clause};

\node[tag] (t4) at (5.4,-2.05) {$x+y\geq2$};
\draw[edge] (h4) -- (t4);
\node[dec] (k1) at (5.4,-2.7) {};
\node[dec] (k2) at (5.4,-3.35) {};
\node[draw=cNavy, fill=cNavy, text=white, inner sep=2pt, font=\scriptsize]
  (ok) at (5.4,-4.0) {$\checkmark$ correct};
\draw[edge] (t4) -- (k1) -- (k2) -- (ok);

\node[tag] (t2) at (9.8,-2.05) {``$x$ and $y$ sum to under 2''};
\node[tag] (t3) at (13.2,-2.05) {``$x+y$ is less than 2''};
\foreach \n in {2,3} {
  \draw[edge] (h\n) -- (t\n);
  \node[dead] (p\n a) at ($(t\n)+(0,-0.65)$) {};
  \node[dead] (p\n b) at ($(t\n)+(0,-1.3)$) {};
  \draw[deadedge] (t\n) -- (p\n a) -- (p\n b);
  \node[text=cAccent, font=\small\bfseries] at ($(t\n)+(0,-0.33)$) {$\times$};
  \node[text=cAccent, font=\scriptsize, anchor=east, align=right]
    at ($(t\n)+(-0.2,-0.65)$) {pruned without\\a verifier call};
}

\node[box, anchor=north west] (fal) at (2.55,-4.55)
  {\textbf{falsify} $x+y<2$: AM--GM gives $x+y\geq2\sqrt{xy}=2$\\[1pt]
   \textbf{minimize} 5 claims $\rightarrow$ 3: $\{x>0,\ xy=1,\ x+y<2\}$\\[1pt]
   \textcolor{cNavy!70}{dropped: $y>0$ (implied) and an unrelated claim}};
\draw[->, hot] (d5.south) |- (fal.west);

\node[box, anchor=north west, fill=cAccent!14] (db) at (10.1,-4.55)
  {\textbf{clause store} (global to the problem)\\[1pt]
   $\neg(x>0\wedge xy=1\wedge x+y<2)$\\[1pt]
   activity of $x+y<2$ increases};
\draw[->, hot] (fal.east) -- node[above, font=\scriptsize, text=cAccent] {learn}
  (db.west);

\draw[->, hot, dashed] ($(db.north west)+(0.35,0)$) -- ++(0,0.55) -|
  ($(t2.south)+(0.9,-0.02)$);
\draw[->, hot, dashed] ($(db.north east)+(-0.6,0)$) |-
  ($(t3.south)+(0.9,-0.6)$) -- ($(t3.south)+(0.9,-0.02)$);
\node[font=\scriptsize, text=cAccent, anchor=west, align=left] at (10.95,-3.95)
  {propagate to branches\\that entail every claim};

\begin{scope}[shift={(11.0,-0.2)}]
  \draw[edge] (0,0) -- (0.45,0);
  \node[font=\scriptsize, anchor=west, text=cInk] at (0.5,0) {live};
  \draw[deadedge] (1.3,0) -- (1.75,0);
  \node[font=\scriptsize, anchor=west, text=cInk] at (1.8,0) {pruned};
  \draw[hot] (2.95,0) -- (3.4,0);
  \node[font=\scriptsize, anchor=west, text=cInk] at (3.45,0)
    {conflict and learning};
\end{scope}
\end{tikzpicture}}
\caption{\textbf{Overview of \method{}.} Four sampled branches share the
problem constraints. On \(b_1\), a falsifier refutes \(x+y<2\) with an AM--GM
witness; deletion minimization reduces the five implicated claims to three, and
the result is learned as a clause in a store that is global to the problem.
Propagation prunes the paraphrased branches \(b_2\) and \(b_3\), which entail
every claim, without another verifier call, while \(b_4\) is kept and reaches
the correct answer. On \(b_1\), search backjumps three decisions to \(d_2\),
which introduced the inequality, and requests a repair that breaks the clause.}
\label{fig:overview}
\end{figure*}

Chain-of-thought prompting exposes intermediate reasoning and often improves accuracy \citep{wei2022cot}, while self-consistency spends additional inference compute on independent samples \citep{wang2023selfconsistency}.
Tree search methods instead explore and revise partial trajectories \citep{yao2023tot,hao2023rap,zhou2024lats}.
These approaches differ in branching and selection, but they usually treat rejected branches as local events: a verifier emits a low score, search backtracks, and later branches can reproduce the same semantic mistake.

This behavior is wasteful when failures share structure.
For example, many solutions to a geometry problem may silently assume that a quadrilateral is cyclic; many answers to a science question may rely on the same reversed causal claim.
Once that assumption has been decisively refuted, a reasoner should not pay to rediscover the contradiction in every paraphrased branch.
Classical constraint solvers address an analogous problem through conflict-driven clause learning (CDCL): a conflict is converted into a reusable constraint, followed by non-chronological backtracking \citep{marques1999grasp,moskewicz2001chaff}.
Natural-language reasoning lacks discrete literals and exact propagation, so this idea cannot be copied directly.

We propose \method, a conflict-driven test-time algorithm for language models.
It introduces three coupled objects:
(i) an \emph{obligation graph} that canonicalizes the claims and dependencies of each reasoning branch;
(ii) a global database of \emph{semantic no-goods}, each denoting a jointly inconsistent set of claims or assumptions; and
(iii) a conflict scheduler that spends verification compute where learned constraints are likely to generalize.
When a branch fails, \method asks a falsifier for a contradiction certificate, minimizes the implicated assumptions, conservatively matches the resulting constraint against all live branches, and backjumps to the latest decision responsible for the conflict (Figure~\ref{fig:overview}).

The contribution is an inference algorithm, not a new verifier or a prompt-only wrapper.
It is compatible with an LLM judge, a process reward model, executable tools, or a formal checker.
Relative to claim-level falsification \citep{xu2026clr}, \method focuses on \emph{cross-branch learning}: a discovered conflict changes the future search space rather than only rescoring the current trace.

Our main contributions are:
\begin{itemize}
    \item a language-level analogue of conflict learning, including obligation canonicalization, deletion-based conflict minimization, conservative semantic subsumption, and non-chronological backjumping;
    \item a budgeted search policy that combines unresolved-obligation risk with VSIDS-style conflict activity;
    \item conditional guarantees for safe pruning and termination, plus an amortization criterion for when conflict learning saves compute; and
    \item a reproducible controlled simulation and an evaluation on four reasoning benchmarks that separates answer accuracy, verifier quality, and conflict reuse.
\end{itemize}

\section{Preliminaries}
\label{sec:prelim}

Given problem \(x\), generator \(G\), verifier \(V\), and token budget \(B\), the objective is to return an answer \(y\) maximizing correctness under total generation and verification cost at most \(B\).
A \emph{branch} \(b=(\tau,A)\) contains a textual trace \(\tau\) and a set of canonical assumptions \(A=\{a_1,\dots,a_m\}\).
An obligation extractor maps it to a directed acyclic hypergraph
\[
  \ledger_b=(O_b,E_b,z_b),
\]
where each obligation \(o_i\in O_b\) is a decision-critical claim, \(E_b\) records which claims support others, and
\(z_b(o_i)\in\{\open,\supported,\refuted\}\).
Canonicalization merges claims only when a bidirectional entailment test passes above threshold \(\theta_{\mathrm{eq}}\).

A \emph{contradiction certificate} is a tuple
\(\gamma=(S,e,v)\), where \(S\subseteq A\cup O_b\) is a set of implicated claims, \(e\) is counterevidence or an executable witness, and \(v\) is the verifier verdict that \(S\) is jointly inconsistent with the problem constraints.
Conflict minimization seeks an inclusion-minimal subset \(S^\star\subseteq S\) that preserves the verdict.
The learned semantic no-good is
\[
  c_{S^\star}:\quad \neg\bigwedge_{q\in S^\star} q.
\]
Unlike a Boolean clause, \(c_{S^\star}\) is applied to another branch only if a conservative matcher establishes that the branch entails every \(q\in S^\star\).

\section{\method}

\subsection{Obligation Graph Construction}

For every newly sampled trace, an extractor emits:
(1) the final answer;
(2) atomic assumptions and derived claims;
(3) support edges;
and (4) a criticality score \(w_i\), estimating whether changing \(o_i\) can change the answer.
The extractor must quote the trace span supporting each node, which makes the representation auditable and reduces unsupported graph completion.
Nodes with equivalent normalized forms share a global identifier, allowing conflicts to transfer across paraphrases.

\subsection{Conflict Discovery and Minimization}

\method selects an unresolved high-risk obligation and prompts a falsifier to produce a concrete failure witness rather than a scalar score.
Accepted witnesses include an algebraic counterexample, a violated rule, an incompatible pair of statements, a failed program execution, or a cited passage that contradicts the claim.
If \(V\) validates the witness, deletion-based minimization removes each implicated assumption in turn and rechecks whether the contradiction remains.
The result need not be cardinality-minimal; inclusion minimality is sufficient for pruning and is cheaper.

\subsection{Semantic Propagation and Backjumping}

The clause database \(\clausedb\) is global to the problem.
For every live branch \(b\), a two-stage matcher first retrieves candidate clauses by embedding or lexical keys, then performs conservative entailment.
If \(b\models q\) for every \(q\in S^\star\), the branch violates \(c_{S^\star}\) and is pruned.
To limit false pruning, \method requires independent agreement or an external checker when available.

Each assumption records the generation decision that introduced it.
After learning \(c_{S^\star}\), \method backjumps to the latest implicated decision whose alternative can break the clause, skipping later decisions unrelated to the conflict.
The generator receives the learned constraint and is asked for a repair that changes at least one member of \(S^\star\).

\subsection{Conflict-Directed Scheduling}

Let \(u_i\) be verifier uncertainty, \(w_i\) answer criticality, \(d_i\) descendant mass in the obligation graph, and \(h_i\) conflict activity.
We select the next obligation by
\[
  \operatorname{priority}(o_i)
  = w_i\bigl(\alpha u_i+(1-\alpha)d_i\bigr)
    + \lambda h_i-\eta\,\widehat{\operatorname{cost}}_i.
\]
Activity is incremented when an obligation appears in a minimized conflict and periodically decayed.
This VSIDS-inspired term concentrates compute on assumptions that explain failures across multiple branches.
When no shared conflicts exist, setting \(\lambda=0\) recovers ordinary risk-directed verification.

\begin{algorithm}[t]
\small
\caption{\method conflict-driven reasoning}
\label{alg:nogo}
\begin{algorithmic}[1]
\Require problem \(x\), generator \(G\), verifier \(V\), budget \(B\)
\State \(\branchset\gets\) sample initial branches from \(G(x)\)
\State \(\clausedb\gets\varnothing\); build obligation graphs for \(\branchset\)
\While{budget remains}
  \State propagate every \(c\in\clausedb\); prune matching branches
  \State \(b,o\gets\) highest-priority live branch and obligation
  \State \(\gamma\gets\Call{Falsify}{x,b,o,V}\)
  \If{\(\gamma\) is validated}
    \State \(S^\star\gets\Call{Minimize}{\gamma,V}\)
    \State \(\clausedb\gets\clausedb\cup\{\neg\bigwedge_{q\in S^\star}q\}\)
    \State update activity; backjump; sample constraint-aware repairs
  \Else
    \State mark \(o\) supported; expand an open dependent obligation
  \EndIf
  \If{a branch has all critical obligations supported}
    \State \Return answer after an independent final check
  \EndIf
\EndWhile
\State \Return highest-coverage surviving answer, or abstain
\end{algorithmic}
\end{algorithm}

\section{Analysis}

\paragraph{Safe pruning.}
We state guarantees relative to explicit assumptions because semantic verification is imperfect.

\textbf{Proposition 1 (conditional pruning soundness).}
Suppose (i) a learned certificate is sound: no valid solution can satisfy every claim in \(S^\star\); and
(ii) the matcher is conservative: it reports \(b\models q\) only when branch \(b\) entails \(q\).
Then pruning any branch matched by \(c_{S^\star}\) cannot remove a valid solution.

\emph{Proof.}
A matched branch entails all members of \(S^\star\).
By certificate soundness, their conjunction is incompatible with validity.
Therefore the branch is invalid. \(\square\)

\textbf{Proposition 2 (finite-universe termination).}
Assume a finite canonical claim universe, no duplicate clauses, and that every iteration either supports a previously open critical obligation, prunes a branch, or adds a new clause.
Then \method terminates after finitely many iterations.

\emph{Proof sketch.}
The number of branch--obligation status updates and distinct clauses is finite; each iteration strictly increases one of these monotone quantities. \(\square\)

\paragraph{When does learning pay?}
Let a conflict recur in \(r\) branches, let rediscovering it cost \(c_v\), let extraction and minimization cost \(c_m\), and let matching against each later branch cost \(c_p\).
Compared with independent verification, learning saves compute iff
\[
  (r-1)c_v > c_m+(r-1)c_p.
\]
Thus conflict learning is most useful when errors are shared, witnesses are cheap to minimize, and semantic matching is cheaper than full verification.
The scheduler's activity term is designed to identify this regime online.

\paragraph{Imperfect components.}
If certificate \(j\) has false-conflict probability at most \(\epsilon_j\) and its matcher has false-subsumption probability at most \(\delta_j\), a union bound gives an upper bound
\(\sum_j(\epsilon_j+\delta_j)\) on erroneous pruning over applied clauses.
This loose bound motivates calibrated thresholds, dual verification, and an abstention option.

\section{Experiments}
\label{sec:experiments}

We evaluate \method{} at two levels.
Section~\ref{sec:simulation} tests the conflict-reuse mechanism in a controlled simulation that does not involve any LLM, and Sections~\ref{sec:setup}--\ref{sec:case} evaluate it end to end on four reasoning benchmarks.

\subsection{Controlled Simulation}
\label{sec:simulation}

\paragraph{Setup.}
We first test the mechanism independently of any particular LLM.
The simulator creates \(256\) candidate branches with shared latent failure motifs.
Independent verification rediscovers each motif in every affected branch.
\method pays an additional minimization cost when a motif is first observed, then prunes later branches through a cheap lookup.
We vary the probability that a branch contains a shared conflict and average over \(200\) seeded trials.

\begin{figure}[t]
  \centering
  \includegraphics[width=0.85\columnwidth]{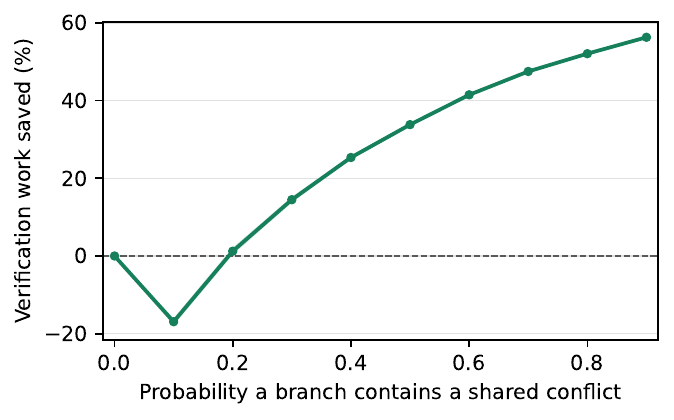}
  \caption{Controlled simulation. Conflict learning becomes cheaper than independent verification as failed branches share more motifs. Shading is a 95\% confidence interval over seeded trials.}
  \label{fig:simulation}
\end{figure}

\newcommand{\SimSavingsHigh}{52.1}
\newcommand{\SimCrossover}{0.2}

\paragraph{Results.}
At shared-conflict probability \(0.8\), constraint reuse reduces mean verification work by \SimSavingsHigh\% in this stylized setting.
The crossover occurs near probability \SimCrossover, consistent with the amortization inequality above.
This is a mechanism check, not evidence of end-task LLM accuracy.

\begin{table*}[t]
\small
\centering
\begin{tabular}{lrrrrrr}
\toprule
Method & MATH-500 & ProofWriter & GPQA & HumanEval & Avg. & Tokens (K) \\
\midrule
Chain-of-thought & 72.4 & 85.3 & 34.8 & 76.2 & 67.2 & \textbf{2.7} \\
Self-consistency & 78.0 & 88.7 & 39.4 & 82.3 & 72.1 & 22.8 \\
Tree search & 79.2 & 90.0 & 40.9 & 84.1 & 73.6 & 29.2 \\
Claim falsification & 80.2 & 91.5 & 42.4 & 85.4 & 74.9 & 26.5 \\
Obligation-only & 80.8 & 92.0 & 43.4 & 86.0 & 75.6 & 27.1 \\
\method & \textbf{81.8} & \textbf{93.0} & \textbf{44.9} & \textbf{87.2} & \textbf{76.7} & 25.8 \\
\midrule
Oracle reachability @ 32K & 85.6 & 96.8 & 51.5 & 91.5 & 81.4 & --- \\
\bottomrule
\end{tabular}
\caption{Accuracy (\%) and mean total tokens per problem, including verification, at the 32K ceiling, averaged over three seeds. The average weights the four tasks equally. The oracle row reports budget-constrained oracle reachability at 32K (Appendix~\ref{app:metrics}), an upper bound for methods under the same budget rather than a deployable method.}
\label{tab:main}
\end{table*}

\subsection{Experimental Setup}
\label{sec:setup}

\paragraph{Tasks.}
We evaluate on four domains: the full MATH-500 test set
\citep{hendrycks2021math}, 600 ProofWriter problems in the open-world setting
\citep{tafjord2021proofwriter}, the full GPQA Diamond set of 198 questions
\citep{rein2024gpqa}, and the full HumanEval set of 164 problems
\citep{chen2021codex}.
The ProofWriter subset contains 120 problems for each depth in
\(\{0,1,2,3,5\}\), balanced across entailment, contradiction, and unknown
labels and selected by the SHA-256 order of sample identifiers, so that the
selection is independent of experimental seeds.
Scores are normalized final-answer accuracy on MATH-500, three-way accuracy on
ProofWriter, multiple-choice accuracy on GPQA, and pass@1 on HumanEval.
Prompts, thresholds, and search hyperparameters are tuned only on disjoint
development sets: 100 MATH training problems, 300 ProofWriter validation
problems, 64 GPQA main questions outside Diamond, and 100 MBPP validation
problems.

\begin{figure}[t]
  \centering
  \includegraphics[width=0.85\columnwidth]{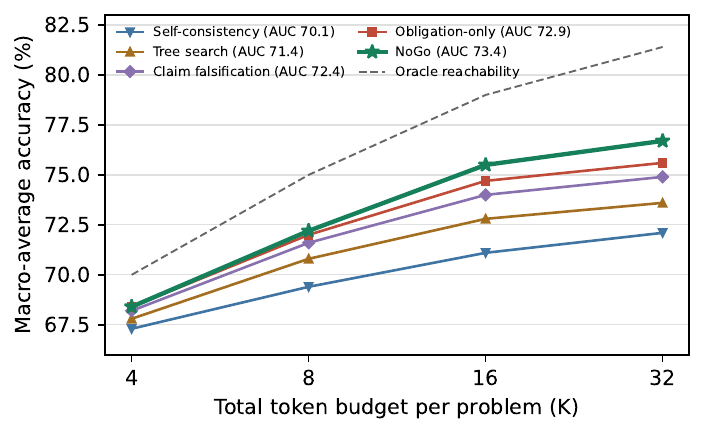}
  \caption{Macro-average accuracy at matched token budgets. The legend reports the area under each accuracy--log-compute curve (AUC); the dashed line is budget-constrained oracle reachability.}
  \label{fig:compute}
\end{figure}

\paragraph{Models and verification.}
The generator is Qwen2.5-7B-Instruct, and the verifier and obligation
extractor share Qwen2.5-14B-Instruct \citep{yang2024qwen25}; clause retrieval
uses the \texttt{bge-small-en-v1.5} embedding model, and no model is
fine-tuned.
The generator samples at temperature 0.7 with top-\(p=0.95\) (temperature 0
for greedy CoT), and the verifier samples at temperature 0.2.
Each verification runs two prompt templates with two derived seeds, and global
pruning requires both to pass the threshold; witnesses confirmed by a code
sandbox, a Python arithmetic check, or the ProofWriter rules skip the second
LLM pass.

\paragraph{Candidate lattice.}
To compare search policies on identical candidates, we build a frozen candidate
lattice for each problem and generation seed: eight initial branches, at most
six decision levels, four candidate continuations of at most 192 tokens per
expanded node, at most 24 live branches, and at most 128 cached nodes.
Each node is determined by the problem, parent node, candidate index, and seed.
All methods read the same lattice and differ only in which nodes they visit,
which claims they verify, which branches they prune, and where they backjump;
pre-generation is not charged, but a method pays the real generation tokens of
every node it visits.
\emph{Oracle lattice reachability} is the percentage of problems whose lattice
contains a correct terminal node; its \emph{budget-constrained} variant asks
whether an omniscient oracle could reveal such a node within the token budget;
and \emph{post-pruning reachability} additionally requires the path to that
node to avoid every node the method pruned.
All metrics are computed per problem and averaged over problems and seeds
(Appendix~\ref{app:metrics}).

\begin{table}[t]
\small
\centering
\begin{tabular}{lrrrr}
\toprule
Task & Reuse & Prec. & Size & Jump \\
\midrule
MATH-500 & 1.7 & 96.2 & 3.1 & 2.6 \\
ProofWriter & 3.2 & 98.1 & 2.3 & 3.8 \\
GPQA & 1.3 & 94.1 & 3.4 & 2.1 \\
HumanEval & 2.4 & 98.8 & 2.6 & 4.1 \\
\bottomrule
\end{tabular}
\caption{Conflict-reuse diagnostics of \method. Reuse is applications per learned constraint, Prec.\ is pruning precision, the percentage of pruning events whose removed subtree contains no correct terminal node, Size is claims per minimized constraint, and Jump is mean backjump distance.}
\label{tab:diagnostics}
\end{table}

\paragraph{Budgets and hyperparameters.}
Total budgets are 4K, 8K, 16K, and 32K tokens per problem, of which at most
1.5K, 3K, 6K, and 12K may be spent on verification.
The budget counts generator and verifier inputs and outputs, obligation
extraction, conflict minimization, and entailment checks.
\method merges obligations at entailment confidence 0.92, propagates clauses
above 0.90, retrieves the four most similar clauses, decays activity by 0.95
every eight iterations, and uses \(\alpha=0.6\), \(\lambda=0.4\), and
\(\eta=0.1\).
These values are selected on the development sets by maximizing the
accuracy--log-compute AUC subject to a canonicalization false-merge rate and
an unsafe-pruning rate of at most 1\%.

\paragraph{Baselines.}
Baselines are greedy chain-of-thought, self-consistency, best-first tree
search, claim-level falsification, and obligation-only search.
Tree search scores nodes with the same verifier but builds no global
constraints; claim falsification attacks the most critical claims with the
same verification stack but rejects only the current branch and backtracks
chronologically; obligation-only search keeps the full obligation graph, risk
scheduling, and local backtracking but discards each conflict after use.
Appendix~\ref{app:baselines} gives the full configurations.
Primary metrics are task accuracy, total tokens, and the area under the
accuracy--log-compute curve (AUC); mechanistic metrics are pruning precision,
conflict reuse, constraint size, backjump distance, and branches pruned without
another verifier call.

\paragraph{System implementation.}
Generation, verification, and bookkeeping run as asynchronous workers on one
server with eight NVIDIA A100 80\,GB GPUs: two serve generator replicas and
six serve verifier and extractor replicas, all with vLLM in BF16, while CPU
workers maintain the lattice, the obligation graphs, the retrieval index, and
the clause database.
Each clause record stores normalized claims, original spans, scope and
quantifiers, witness, verifier scores, introducing decision levels, activity,
and usage count.
The database is capped at 128 clauses per problem; when full, clauses with low
activity and no recent propagation are evicted.
Deletion minimization needs at most \(|S|+1\) verifier calls for an initial
conflict set \(S\), so only the six highest-criticality implicated claims are
considered.
All methods share answer extraction, stopping rules, and token accounting.
Every configuration is run end to end with three generation seeds, and all
reported values are averages over these seeds.

\subsection{Main Results}
\label{sec:results}

In Table~\ref{tab:main}, \method attains the highest accuracy on every task and a 76.7\% average, 1.1 points above obligation-only search, 1.8 points above claim falsification, and 3.1 points above tree search.
Because obligation-only search performs the same decomposition and verification but discards learned constraints, this gap isolates the contribution of cross-branch learning.
\method also uses fewer tokens than every other search method: 25.8K per problem, 4.8\% fewer than obligation-only search and 11.6\% fewer than tree search.
Only self-consistency is cheaper (22.8K), at 4.6 points lower accuracy.
Relative to obligation-only search, the gain is largest on GPQA (+1.5) and smallest on MATH-500 and ProofWriter (+1.0 each).
Oracle reachability at 32K averages 81.4\%, leaving 4.7 points of headroom above \method.

Figure~\ref{fig:compute} shows the signature predicted by the amortization analysis.
At 4K tokens, before many reusable conflicts have accumulated, \method ties obligation-only search (68.4\%); the gap then grows to 0.8 points at 16K and 1.1 points at 32K, and the gap to self-consistency grows from 1.1 to 4.6 points.
\method attains the highest AUC (73.4), 0.5 above obligation-only search and 3.3 above self-consistency.
The oracle ceiling rises faster than any method, from 70.0\% at 4K to 81.4\% at 32K.

\subsection{Conflict-Reuse Diagnostics}

\begin{figure}[t]
  \centering
  \includegraphics[width=\columnwidth]{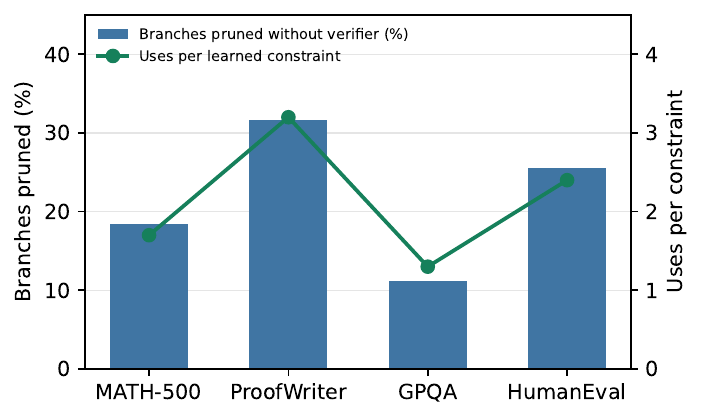}
  \caption{Conflict reuse per task: fraction of branches pruned without a new verifier call (bars, left axis) and mean uses per learned constraint (line, right axis).}
  \label{fig:reuse}
\end{figure}

Table~\ref{tab:diagnostics} shows that conflict reuse is strongly domain dependent.
ProofWriter, whose rule-based problems contain short, repeated logical motifs, has the highest reuse (3.2 applications per learned constraint) and the smallest constraints (2.3 claims).
GPQA, whose claims are more instance-specific, has the lowest reuse (1.3) and the largest constraints (3.4 claims).
Pruning precision stays above 94\% on every task and is highest where witnesses are executable or rule-checked (98.8\% on HumanEval and 98.1\% on ProofWriter), and these two tasks also have the longest backjumps (4.1 and 3.8 decisions).
Figure~\ref{fig:reuse} shows that verifier-free pruning follows the same ordering: 31.7\% of ProofWriter branches are pruned without a new verifier call, compared with 11.2\% on GPQA.
GPQA nonetheless shows the largest accuracy gain over obligation-only search in Table~\ref{tab:main}, which suggests that reuse frequency alone does not determine the benefit.

\subsection{Ablation Study}

\begin{table}[t]
\small
\centering
\setlength{\tabcolsep}{4pt}
\begin{tabular}{lrrr}
\toprule
Variant & Avg. & Tokens & Post.\ \\
 & acc. & (K) & reach. \\
\midrule
\method & \textbf{76.7} & 25.8 & 80.1 \\
\quad no global reuse & 75.6 & 27.1 & 81.4 \\
\quad no minimization & 76.0 & 26.7 & 80.6 \\
\quad no backjumping & 75.9 & 28.4 & 80.1 \\
\quad no activity score & 76.3 & 26.5 & 80.2 \\
\quad no canonicalization & 75.8 & 26.8 & 81.0 \\
\quad single verifier & 75.0 & \textbf{23.4} & 77.8 \\
\bottomrule
\end{tabular}
\caption{Ablations of \method: macro-average accuracy (\%), mean tokens per problem, and post-pruning reachability (\%).}
\label{tab:ablation}
\end{table}

Table~\ref{tab:ablation} shows that every component contributes.
Removing global reuse reduces \method to obligation-only search: accuracy drops by 1.1 points and token use rises by 5\%, while post-pruning reachability returns to the full 81.4\% because nothing is pruned.
Removing backjumping costs 0.8 points and causes the largest token increase (28.4K, 10\% more) without changing reachability, so backjumping mainly contributes efficiency.
Removing canonicalization costs 0.9 points and raises reachability to 81.0\%, consistent with paraphrased conflicts no longer matching.
Removing minimization or the activity score costs 0.7 and 0.4 points, respectively.
A single verifier uses the fewest tokens (23.4K) but loses 1.7 points of accuracy and lowers post-pruning reachability to 77.8\%, which shows that a weaker check prunes valid branches and motivates dual verification.
For full \method, pruning removes the last correct path on 1.3 points of problems (81.4\% budget-constrained reachability versus 80.1\% after pruning), and the remaining search gap between post-pruning reachability and accuracy is 3.4 points.

\subsection{Case Study}
\label{sec:case}

We trace one algebra problem from the measured runs, with \(x>0\), \(y>0\),
and \(xy=1\), in which three sampled branches assume \(x+y<2\), each in
different wording.
An arithmetic checker supplies the witness \(x+y\geq2\) by AM--GM.
The initial certificate implicates five claims.
Deletion minimization removes \(y>0\), which already follows from \(x>0\) and
\(xy=1\), together with one unrelated claim, and yields the three-claim
constraint
\[
\neg(x>0\wedge xy=1\wedge x+y<2).
\]
Canonicalization maps the paraphrased assumptions of the two other branches to
the same claim, so propagation prunes both without new verification, saving
two verifier calls; neither pruned branch contained a correct path.
The search then backjumps three decisions to the one that introduced the
inequality and requests a repair.
Table~\ref{tab:case} summarizes these statistics, and
Figure~\ref{fig:overview} illustrates the same example.

\begin{table}[t]
\small
\centering
\begin{tabular}{lr}
\toprule
Case statistic & Value \\
\midrule
Initial implicated claims & 5 \\
Minimized constraint size & 3 \\
Other matching branches & 2 \\
Branches pruned without new verification & 2 \\
Backjump distance (decisions) & 3 \\
Verifier calls saved & 2 \\
Correct paths wrongly pruned & 0 \\
\bottomrule
\end{tabular}
\caption{Statistics of the case study in Section~\ref{sec:case}.}
\label{tab:case}
\end{table}

\section{Related Work}
\label{sec:related}

\paragraph{Inference-time reasoning.}
Chain-of-thought \citep{wei2022cot} and self-consistency \citep{wang2023selfconsistency} establish single-path and repeated-sampling baselines.
Tree of Thoughts \citep{yao2023tot}, RAP \citep{hao2023rap}, and LATS \citep{zhou2024lats} add explicit search, planning, or reflection.
Structured approaches make the dependencies between reasoning steps explicit: SWAP plans over an entailment graph of reasoning steps \citep{xiong2025deliberate}, and MLR alternates between a high-level planner that emits structured step descriptors and a low-level executor \citep{xiong2026enhancing}.
Repeated sampling scales predictably but can require large budgets \citep{brown2024monkeys}; adaptive test-time compute aims to spend those budgets selectively \citep{snell2024scaling}.
\method is complementary: it changes what search remembers after a failed branch.

\paragraph{Verification and falsification.}
Process supervision evaluates intermediate steps \citep{lightman2023verify}, while generative and process verifiers learn richer feedback signals \citep{zhang2024generative,setlur2024rewarding}.
Chain-of-Verification independently checks generated claims \citep{dhuliawala2023verification}.
Recent claim-level reliability assessment targets decisive claims and searches for negative evidence \citep{xu2026clr}; formal-evidence systems decompose proofs into typed obligations \citep{wang2026faithsieve}.
In contrast, \method treats a verified contradiction as a \emph{persistent learned constraint} shared by the entire search.

\paragraph{Conflict-driven search.}
CDCL SAT solvers learn clauses from conflicts and backjump over irrelevant decisions \citep{marques1999grasp,moskewicz2001chaff}.
Our setting replaces Boolean literals with canonical natural-language claims, exact implication with a conservative semantic matcher, and resolution proofs with verifier-backed contradiction certificates.
These relaxations motivate explicit confidence controls and conditional, rather than absolute, guarantees.

\section{Conclusion}

Most test-time reasoning systems forget why a branch failed.
\method converts verified failures into semantic no-goods that persist across branches, enabling global pruning and non-chronological repair.
The algorithm offers a concrete route from repeated sampling toward cumulative search: inference compute not only explores more candidates, but also learns which regions of reasoning space should never be revisited.
On four reasoning benchmarks, conflicts recur often enough, and can be matched safely enough, with pruning precision above 94\%, for \method to improve accuracy over obligation-only search while using fewer tokens.

\section*{Limitations}

\method{} is most effective where contradictions admit checkable witnesses, such as arithmetic, executable code, and rule-based reasoning; in these domains a learned constraint can be validated before it prunes other branches.
Conservative matching, dual verification, and abstention keep pruning safe as semantic matching becomes less reliable, at the cost of some reuse.

\bibliography{references}

\newpage

\appendix
\section{Prompt Interfaces}

\paragraph{Obligation extraction.}
Return a JSON object with the final answer, atomic assumptions, derived claims, dependency edges, criticality scores, and exact supporting spans.
Do not add claims absent from the trace.

\paragraph{Falsification.}
Given one target obligation and its ancestors, search for a concrete contradiction witness.
Return \texttt{NO\_WITNESS} unless the witness can be independently checked.
List only assumptions necessary to reproduce the contradiction.

\paragraph{Subsumption.}
For each claim of a learned clause, decide whether the candidate branch entails it in the same scope.
Quantifier direction, negation, units, and entity identity must match.
Return \texttt{UNKNOWN} on ambiguity; only unanimous \texttt{ENTAILED} decisions permit pruning.

\section{Baseline Configurations}
\label{app:baselines}

\paragraph{Tree search.}
Best-first tree search starts from eight branches and uses branching factor 4,
maximum decision depth 6, at most 24 live branches, and 192-token expansions.
The 14B verifier scores each node as
\(0.6\,P(\text{answerable and correct})+0.4\,P(\text{prefix consistent})\),
and ties are broken in favor of the cheaper node.
Every complete answer must pass an independent final verification.
The search builds no global constraints and does not propagate conflicts
across branches.

\paragraph{Claim falsification.}
This baseline extracts at most 12 atomic claims from a complete trace, ranks
them by answer criticality, and in each round verifies the highest-risk claim
together with its necessary ancestors.
The falsifier produces at most one concrete counterexample, using the same
two-pass verification and external checkers as \method.
A valid contradiction rejects only the current branch, after which the search
backtracks one level chronologically and resamples.
It performs no conflict minimization, stores no global clauses, performs no
cross-branch canonical matching, and uses no activity score.

\paragraph{Obligation-only search.}
Obligation-only search keeps the full obligation graph, risk-directed
scheduling, and local backtracking of \method, but discards each conflict
after verification instead of reusing it across branches.

\section{Reachability and Pruning Metrics}
\label{app:metrics}

For problem \(i\), let \(L_i=(V_i,E_i)\) be its frozen lattice with root
\(r_i\) and terminal nodes \(T_i\), and let \(s_i(t)\in\{0,1\}\) be the
official task scorer applied to terminal node \(t\).
All metrics below are computed as 0/1 values per problem and then averaged
over problems and seeds.

\paragraph{Oracle lattice reachability.}
Ignoring budgets and pruning, a problem is reachable if its lattice contains a
correct terminal node:
\[
R_i^{\mathrm{oracle}}=\mathbb{1}\bigl[\exists\,t\in T_i:\ s_i(t)=1\bigr].
\]

\paragraph{Budget-constrained reachability.}
With \(C_i^\star(t)\) the minimum token cost of revealing terminal node \(t\)
from the root,
\[
R_i^{B}=\mathbb{1}\bigl[\exists\,t\in T_i:\ s_i(t)=1,\ C_i^\star(t)\leq B\bigr].
\]
This quantity asks whether an omniscient oracle could reach a correct answer
within budget \(B\), not whether an actual search policy finds it.

\paragraph{Post-pruning reachability.}
With \(P_i\) the nodes or edges that the method finally prunes,
\[
\begin{aligned}
R_i^{\mathrm{post},B}=\mathbb{1}\bigl[&\exists\,t:\ s_i(t)=1,\
C_i^\star(t)\leq B,\\
&\operatorname{path}(r_i,t)\cap P_i=\varnothing\bigr],
\end{aligned}
\]
so at least one correct path survives pruning within the budget.
The last-correct-path loss is
\(\frac{1}{N}\sum_i\bigl(R_i^{B}-R_i^{\mathrm{post},B}\bigr)\), and the search
gap is \(\frac{1}{N}\sum_i R_i^{\mathrm{post},B}\) minus the actual accuracy.

\paragraph{Pruning precision.}
A pruning event \(p\) is safe if and only if its removed subtree contains no
correct terminal node,
\(\operatorname{Safe}(p)=\mathbb{1}\bigl[\nexists\,t\in\operatorname{Desc}(p):
s_i(t)=1\bigr]\), and pruning precision is the fraction of safe pruning
events.
Correctness uses the normalized final-answer scorer on MATH-500, the official
three-way labels on ProofWriter, the correct option on GPQA, and the official
unit tests on HumanEval.
A pruned branch whose current trace contains an error still counts as unsafe
if one of its descendants corrects itself and reaches a correct answer,
because the pruning removed a correct path from the lattice.

\end{document}